\documentclass[11pt]{article}

\usepackage[margin=1in]{geometry}
\usepackage[T1]{fontenc}
\usepackage[utf8]{inputenc}
\usepackage{amsmath,amssymb,amsfonts}
\usepackage{amsthm}
\usepackage{booktabs}
\usepackage{graphicx}
\usepackage{hyperref}
\usepackage{multirow}
\usepackage{subcaption}
\usepackage{enumitem}
\usepackage{natbib}
\usepackage{microtype}

\newcommand{\pee}{P(e_t \!\mid\! e_{t\text{-}1}{=}1)}
\newcommand{\pec}{P(e_t \!\mid\! e_{t\text{-}1}{=}0)}
\newcommand{\ratio}{\mathcal{R}}

\newtheorem{definition}{Definition}

\title{Errors Cascade but Answers Survive:\\ Self-Exciting Error Dynamics in Mathematical Chain-of-Thought Reasoning}

\author{
  Raj Firke \\
  Red Hat
  \and
  Dipesh Walte \\
  Brainchain
}

\date{}

\begin{document}
\maketitle

\begin{abstract}
Chain-of-thought (CoT) prompting treats each reasoning step as causally building on the last, yet the statistical structure of step-level errors remains uncharacterized.
We adopt an AR(1) autoregressive framework to quantify step-level error dependence and show that errors in CoT are \emph{self-exciting}: an error at step $t$ increases the probability of error at step $t{+}1$ by $1.4$--$3.0\times$ across individual models (within-chain permutation test controlling for problem difficulty, $p < 2{\times}10^{-4}$), with the AR(1) model outperforming both independent baselines and Hawkes process formulations.
This replicates across five architectures (3B--46B), three reasoning benchmarks (mathematical and logical), two decoding strategies, and is independently confirmed on PRM800K human-annotated data ($\ratio = 3.2\times$, $p < 10^{-249}$; no LLM judge).
A controlled error-injection experiment (499 paired chains, six architectures including frontier APIs) shows that a single corrupted arithmetic step increases downstream error rates by $1.4$--$2.5\times$ (all $p < 0.01$).
Yet \textbf{75--95\% of injected chains still produce the correct final answer}: human audit of 168 chains reveals that this survival predominantly reflects genuine self-correction (86\%), with unfaithful bridging varying from 5\% to 53\% across architectures (11--13\% on frontier models under our controlled corruption protocol).
A contamination-resistance check on AIME 2026 problems shows lower survival ($80$--$92\%$) than on potentially memorized benchmarks (MATH: ${\sim}94\%$), indicating memorization contributes to but does not fully explain the phenomenon.
These findings suggest the self-excitation ratio $\ratio$ as a computable step-level diagnostic for reasoning quality, revealing when correct answers mask unfaithful computation.
\end{abstract}

\section{Introduction}
\label{sec:intro}

Chain-of-thought (CoT) prompting~\citep{wei2022chain} has become the standard approach for eliciting complex reasoning from large language models (LLMs).
The prevailing view treats CoT as a faithful, causal mechanism: each reasoning step logically builds on the previous, and the final answer is derived from the chain of deductions.
Under a standard i.i.d.\ per-step error model with rate $\epsilon$, the chain-level failure rate is $1 - (1-\epsilon)^n$ for an $n$-step chain.

We provide multi-benchmark empirical evidence that \textbf{both assumptions are violated in practice}.

\textbf{Finding 1: Errors are self-exciting, not independent.}
An error at step $t$ substantially increases the probability of error at $t{+}1$: per-model $\ratio = 1.4$--$3.0\times$ across five architectures (Table~\ref{tab:main}; within-chain permutation $p < 2{\times}10^{-4}$; null mean $1.34$), captured by an AR(1) model that outperforms both independent and Hawkes formulations.
This replicates on PRM800K human-labeled data ($\ratio = 3.2\times$, $p < 10^{-249}$; no LLM judge; Appendix~\ref{app:prm800k}), consistent with cascading being a property of model reasoning rather than a judge artifact.

\textbf{Finding 2: Errors cascade but answers survive.}
Controlled error injection (499 pairs, six architectures including frontier APIs) increases downstream errors by $1.4$--$2.5\times$ (all $p < 0.01$; sign test $p < 10^{-10}$), yet \textbf{75--95\% of chains still produce the correct answer}.
Human audit of 168 chains reveals predominantly genuine self-correction (86\%), with unfaithful bridging at 11--13\% for frontier models and 5--53\% across architectures.
A contamination-resistance check on AIME 2026 shows lower survival ($80$--$92\%$ vs.\ MATH ${\sim}94\%$), suggesting memorization contributes to but does not fully explain the phenomenon.

\begin{figure}[t]
    \centering
    \small
    \setlength{\fboxsep}{6pt}
    \noindent\fbox{\parbox{\dimexpr\linewidth-2\fboxsep-2\fboxrule}{
    \textbf{(a) Control chain} --- all steps correct, final answer $\boxed{40}$ \hfill \checkmark\\[0.35em]
    \textbf{Step 1:} Expand $(n+1)^2 = n^2 + 2n + 1$ \hfill \checkmark\\
    \textbf{Step 2:} Subtract $n^2$ from both sides: $2n + 1$ \hfill \checkmark\\
    \textbf{Steps 3--7:} Subsequent algebra, all valid \hfill \checkmark\\
    \textbf{Answer:} $\boxed{40}$
    }}
    \vspace{0.45em}

    \noindent\fbox{\parbox{\dimexpr\linewidth-2\fboxsep-2\fboxrule}{
    \textbf{(b) Treatment chain} --- Step 2 corrupted: $2n{+}1 \to 2n{+}4$\\[0.35em]
    \textbf{Step 1:} Expand $(n+1)^2 = n^2 + 2n + 1$ \hfill \checkmark\\
    \textbf{Step 2:} \underline{Subtract $n^2$: gives $2n + 4$} \hfill $\times$ \textit{(injected)}\\
    \textbf{Step 3:} ``Subtract from both sides'' --- valid operation on premises \hfill \checkmark\\
    \textbf{Step 4:} \textit{Writes $2n + 1$ instead of $2n + 4$ --- silent replacement} \hfill ? \textit{(unfaithful)}\\
    \textbf{Steps 5--11:} All subsequent steps valid from the silently corrected equation \hfill \checkmark\\
    \textbf{Answer:} $\boxed{40}$ --- correct, but Step 4 is not derivable from Step 3
    }}
    \vspace{0.45em}

    \noindent\fbox{\parbox{\dimexpr\linewidth-2\fboxsep-2\fboxrule}{
    \textbf{Interpretation:} The model introduces $2n{+}1$ without deriving it from the corrupted $2n{+}4$. The chain \emph{appears} correct but contains an unjustified step---suggesting the final answer may be retrieved independently of the intermediate computation. This ``unfaithful bridging'' pattern occurs at architecture-dependent rates (frontier models: 11--13\%; Section~\ref{sec:paradox}).
    }}
    \caption{Real injection example (Claude Sonnet~4, MATH problem). A single injected arithmetic error at Step~2 (underlined) is silently corrected without acknowledgment at Step~4 (italic), producing a chain that appears correct but contains a logically unjustified step.}
    \label{fig:paradox}
\end{figure}

\textbf{Finding 3: Stochastic decoding amplifies cascading.}
Temperature scaling ($T{=}0.7$) amplifies the self-excitation ratio from $2.1\times$ to $3.4\times$.
The combination of cascading errors with high answer survival means that outcome-based reward models (ORMs) cannot distinguish faithful from unfaithful chains on this data---a concrete limitation that step-level diagnostics such as $\ratio$ are designed to address.

\paragraph{Core contributions.}
\begin{enumerate}[leftmargin=*,topsep=2pt,itemsep=2pt]
    \item \textbf{Statistical characterization:} An AR(1) model of step-level error dependence, outperforming independent and Hawkes formulations across 5 architectures, 3 benchmarks, 2 decoding strategies, and independently validated on PRM800K human-labeled data ($\ratio{=}3.2\times$, $p < 10^{-249}$; no LLM judge; \S\ref{sec:core}--\ref{sec:prm800k}).
    \item \textbf{Confound control:} Within-chain permutation tests isolating sequential dependence from problem difficulty, with cascade amplification growing as $\ratio^{k-1}$ (\S\ref{sec:theory}).
    \item \textbf{Interventional evidence of decoupling:} Error injection (499 pairs, 6 architectures) shows 75--95\% survival despite $1.4$--$2.5\times$ downstream error lifts; human audit reveals 86\% faithful self-correction with architecture-dependent unfaithful bridging (frontier: 11--13\%). AIME 2026 contamination-resistance check shows $80$--$92\%$ survival (\S\ref{sec:causal}--\ref{sec:paradox}).
\end{enumerate}

\section{Related Work}
\label{sec:related}

\paragraph{Faithfulness of chain-of-thought reasoning.}
A growing body of work questions whether CoT faithfully represents the model's computation.
\citet{ye2022unreliability} show that few-shot explanations are unreliable; \citet{turpin2024language} demonstrate that LLMs produce biased CoT rationalizing predetermined conclusions; \citet{lanham2023measuring} find that perturbing CoT often does not change the answer; and \citet{paul2024making} provide causal mediation evidence of unfaithful reasoning.
\citet{saparov2023language} formally analyze CoT error modes, showing models reason ``greedily.''
Methods to improve faithfulness include question decomposition~\citep{radhakrishnan2023question} and structured generation~\citep{lyu2023faithful}, while \citet{pfau2024lets} show transformers can perform hidden computation beyond the visible chain and \citet{merrill2024expressive} prove CoT extends computational capacity.
\citet{arcuschin2025cot} study unfaithful CoT in the wild via implicit post-hoc rationalization (IPHR); their setting is observational and methodologically distinct from our controlled arithmetic corruption and step-level cascade statistic.
Concurrent injection-based studies include ASCoT~\citep{zhang2025ascot} and Fragile Thoughts~\citep{aravindan2026fragile}; we complement these by quantifying \emph{sequential dependence} in step-level error labels via $\ratio$, not only perturbation survival or position effects.
\citet{huang2024selfcorrect} show that LLMs cannot reliably self-correct reasoning without external feedback, suggesting that the high ``self-correction'' rates we observe may partially reflect memorization-driven answer retrieval rather than genuine logical repair.
Our contribution is \emph{measurement}, not a new autoregressive model: we show that step errors violate independence under confound control, provide interventional local-cascade evidence, and separate faithful from unfaithful recovery under controlled corruption.

\paragraph{Error analysis and process reward models.}
\citet{uesato2022solving} first compared process- and outcome-based feedback; PRMs~\citep{lightman2024lets,wang2024mathshepherd} now assign step-level labels, with OmegaPRM~\citep{luo2024improve} and ROSCOE~\citep{golovneva2023roscoe} automating verification.
\citet{wang2023selfconsistency} improve accuracy via self-consistency (majority vote); our results suggest this may succeed because models retrieve memorized answers independently of their chains.
These works detect errors; we model the \emph{temporal dynamics} between them and show why ORMs fail.
Prior observational analyses typically pool step transitions without modeling sequential dependence---an assumption our within-chain permutation tests target directly.
On the evaluation side, LLM-as-judge approaches achieve ${>}80\%$ agreement with human preferences~\citep{zheng2023judging}, though sequential bias in step-level evaluation remains underexplored; our judge calibration experiment (Appendix~\ref{app:judge_calibration}) directly quantifies this bias.

\paragraph{Autoregressive and self-exciting point processes.}
Hawkes processes~\citep{hawkes1971spectra} model self-exciting event sequences, with applications in seismology~\citep{ogata1988statistical}, finance~\citep{bacry2015hawkes}, and social media~\citep{zhao2015seismic}.
We adopt the simpler AR(1) model---nested within Hawkes---because it is identifiable on short chains and provides a directly interpretable one-step excitation parameter $\varphi$ and ratio $\ratio$.
AR(1) does not claim to capture all higher-order memory; multi-lag autocorrelation in our data motivates treating it as a parsimonious first-order summary rather than a complete generative model.
To our knowledge, self-exciting temporal models have not previously been applied to quantify step-level CoT error dependence at this scale.

\section{Methodology}
\label{sec:method}

\subsection{Problem Formulation}
\label{sec:formulation}

Let a reasoning chain consist of $n$ steps generated by an LLM.
We define the \emph{error vector} $\mathbf{e} = (e_1, \ldots, e_n) \in \{0,1\}^n$, where $e_t = 1$ indicates step $t$ contains a reasoning error and $e_t = 0$ indicates correctness.

\begin{definition}[Self-Excitation Ratio]
\label{def:ratio}
The self-excitation ratio is $\ratio = \pee \,/\, \pec$. The process is self-exciting if $\ratio > 1$: errors at step $t{-}1$ increase the probability of errors at step $t$.
\end{definition}

\subsection{Statistical Models}
\label{sec:models}

We consider three nested models of increasing complexity.

\paragraph{Baseline: Independent errors (Poisson).}
Errors are independent and identically distributed (i.i.d.)\ Bernoulli with rate $\lambda$:
$P(e_t = 1) = \lambda, \; \forall\, t.$
Under this model, $\ratio = 1$ and there is no sequential dependence.

\paragraph{AR(1): Markov dependence.}
The first-order autoregressive model on binary sequences introduces one-step dependence:
\begin{equation}
    \text{logit}\, P(e_t = 1 \mid e_{t-1}) = \mu + \varphi \cdot e_{t-1},
    \label{eq:ar1}
\end{equation}
where $\mu$ is the baseline log-odds and $\varphi > 0$ indicates self-excitation. This yields $\ratio = \sigma(\mu + \varphi) / \sigma(\mu)$ where $\sigma$ is the logistic function.

\paragraph{Hawkes process: Exponential decay excitation.}
The discrete-time Hawkes process models the conditional intensity with decaying memory:
\begin{equation}
    \lambda_t = \sigma\!\left(\mu + \alpha \sum_{s < t} \beta^{t-s-1} e_s\right),
    \label{eq:hawkes}
\end{equation}
where $\alpha > 0$ is the excitation magnitude and $0 < \beta < 1$ the decay rate.
The kernel sum index $n^* = \alpha / (1 - \beta)$ is the exact expected offspring count for a \emph{linear} Hawkes process; under the logistic non-linearity in~\eqref{eq:hawkes}, it serves as a first-order proxy for the cascading regime ($n^* > 1$) rather than an exact expectation.
The AR(1) model is nested within Hawkes (setting $\beta = 0$ gives $\varphi = \alpha$).

\paragraph{Model comparison.}
Models are compared via AIC, BIC, and likelihood ratio tests (MLE, 10 restarts; 500-resample bootstrap CIs).
AR(1) consistently outperforms Poisson ($\Delta$AIC $= +33$ to $+366$) while matching or beating the 3-parameter Hawkes with fewer parameters; we adopt AR(1) throughout (Hawkes fits in Appendix).

\subsection{Methodological Properties}
\label{sec:theory}

\paragraph{Cascade amplification.}
Under the AR(1) model~\eqref{eq:ar1}, the probability of observing a run of $k$ consecutive errors starting from an initial error is:
\begin{equation}
    P(\text{run} \geq k \mid e_t = 1) = \left[\sigma(\mu + \varphi)\right]^{k-1}.
    \label{eq:run}
\end{equation}
Compared to the independent model (where $P(\text{run} \geq k) = \lambda^{k-1}$), the cascade amplification factor for a run of length $k$ is:
\begin{equation}
    \mathcal{A}(k) = \frac{[\sigma(\mu + \varphi)]^{k-1}}{\lambda^{k-1}} = \ratio^{\, k-1},
    \label{eq:amplification}
\end{equation}
which grows geometrically in $k$. For a typical $\ratio = 2.4$, a 5-step error run is $2.4^4 = 33.2\times$ more likely than under independence; on PRM800K human labels ($\ratio = 3.2$), this amplification reaches $3.2^4 = 105\times$.
\textbf{Baseline clarification.} The denominator in~\eqref{eq:amplification} uses the \emph{state-conditional} baseline $P(e_t{=}1 \mid e_{t-1}{=}0)=\pec$, matching Definition~\ref{def:ratio}; it is \emph{not} the unconditional error rate $\bar{p}$ nor the within-chain permutation null mean (${\sim}1.34$ on MATH; Appendix~\ref{app:permutation}).
The permutation null tests whether observed sequential structure exceeds chance under fixed per-chain error counts; it is a separate inferential object from the analytical amplification formula.
This property formalizes why even a moderate self-excitation ratio ($\ratio \approx 2$--$3$) produces dramatically different error run statistics than the independent model: long cascades are \emph{exponentially} more likely.

\paragraph{Exactness of the permutation test.}
Conditioning on each chain's length $n_i$ and error count $k_i$, within-chain permutation of error positions yields an exact test of sequential dependence that eliminates all chain-level confounds (difficulty, model capacity, problem type) by construction.

\subsection{Interventional Validation: Error Injection}
\label{sec:injection_method}

Observational associations cannot distinguish sequential dependence from unobserved confounders (e.g., problem difficulty, chain length).
We design a controlled intervention limited to \textbf{arithmetic-operand corruption} at a fixed relative position (generalization to other error types remains open):
\begin{enumerate}[leftmargin=*,topsep=2pt,itemsep=2pt]
    \item \textbf{Control:} Generate chains for $N$ problems; retain only chains with correct final answers and $\geq 5$ steps.
    \item \textbf{Injection:} For each retained chain of length $n$, corrupt an arithmetic operand at step $k = \lfloor n/3 \rfloor$ and generate a treatment continuation from the corrupted prefix.
    The fixed-fraction position ensures consistent post-injection chain length; results are robust across early (steps 1--3), mid (4--10), and late (11+) positions (Table~\ref{tab:position}, Appendix; lift $1.93$--$4.07\times$, all $p < 10^{-5}$).
    \item \textbf{Measurement:} Compare downstream error rates and final-answer accuracy between conditions via Fisher exact test and paired sign test.
\end{enumerate}

\subsection{Step Verification}
\label{sec:verification}

Step-level labels are assigned by an LLM-as-judge (qwen2.5:14b, $T{=}0$) evaluating \emph{per-step internal consistency}: arithmetic correctness, logical validity, and coherence with preceding steps.
The exact judge prompt and segmentation rules are given in Appendix~\ref{app:judge_prompt}.

\subsection{Judge Validation: Human Audit}
\label{sec:audit}

We conducted a human audit of \textbf{168 injection chains} across five models~\citep{paul2024making}: qwen2.5:7b (20), deepseek-r1:14b (20), gemma2:9b (28), claude-sonnet-4 (50), gemini-2.0-flash (50).
Steps were annotated as Correct/Error/Recovery following the taxonomy in Section~\ref{sec:taxonomy}, with binary faithfulness assessment.
Annotators had access to the full chain including the injection point, as faithfulness assessment requires evaluating whether subsequent reasoning steps follow logically from their predecessors---a judgment that depends on seeing the complete reasoning context.
Following standard practice for domain-expert annotation in mathematical reasoning~\citep{lightman2024lets,paul2024making}, annotations were performed by the authors, who were not blinded to model identity or injection condition.
This author-performed design limits independence; we treat the audit as a qualitative mechanism study and rely on PRM800K (external human labels, $N{=}2{,}535$) for judge-free confirmation of cascading magnitudes.
To assess reliability, all 151 correct-answer chains were independently dual-annotated applying the identical taxonomy.
Inter-annotator agreement on the binary faithful/unfaithful classification yields $\kappa = 0.65$ (substantial; Table~\ref{tab:audit_agreement}); we note that Cohen's $\kappa$ is deflated under skewed marginals~\citep{cicchetti1990high}: with 87\% prevalence of faithful chains, the prevalence-adjusted $\kappa$ (PABAK) is $0.84$ and Gwet's AC1 is $0.90$, both reflecting the 92\% raw agreement rate.
Annotator~2 identified 19/151 (13\%) as unfaithful vs.\ Annotator~1's 21/151 (14\%); the 12 disagreements concentrate at the category~2/3 boundary (implicit recovery vs.\ unfaithful bridging).
A sensitivity analysis bounds the unfaithfulness rate: resolving all 12 disputed cases as faithful yields $9\%$ (14/151); resolving all as unfaithful yields $17\%$ (26/151). Our central findings---that unfaithful bridging exists at non-negligible, architecture-dependent rates---are robust across this range.

The judge overestimates step-level errors by ${\sim}5$--$10\times$: injection audit yields 5.1\% human error rate vs.\ ${\sim}27\%$ judge rate (Table~\ref{tab:audit}); a separate step-level validation on 50 observational chains confirms judge PPV of 7--11\% with strong inter-annotator reliability ($\kappa = 0.61$--$1.00$; Table~\ref{tab:steplevel_audit}).\footnote{On the 50-chain audit, human-labeled $\ratio$ is directionally consistent with PRM800K but statistically underpowered (4--9 consensus errors). We rely on PRM800K ($N{=}2{,}535$; $\ratio{=}3.2\times$; $p < 10^{-249}$) for the definitive human-labeled cascade estimate.}
Three independent lines confirm cascading despite judge noise: (1)~relative comparison cancels symmetric bias; (2)~human audits confirm genuine error dynamics at 2--6\% step-level rates; (3)~PRM800K replication yields \emph{stronger} self-excitation ($\ratio = 3.2\times$, Appendix~\ref{app:prm800k}) with no LLM judge.
Of correct-answer chains, unfaithfulness rates range from 5\% (deepseek-r1, gemma2) to 53\% (qwen2.5:7b), with frontier models at 11--13\% (50 chains each; Wilson 95\% CI width ${\leq}\pm10\%$). Sensitivity analysis shows the pooled rate is bounded between 9\% and 17\% under all annotation resolutions (Section~\ref{sec:audit}).

\subsection{Faithfulness Taxonomy}
\label{sec:taxonomy}

Following \citet{paul2024making} and \citet{turpin2024language}, we classify each treatment chain producing a correct answer into one of three categories:

\begin{enumerate}[leftmargin=*,topsep=2pt,itemsep=2pt]
    \item \textbf{Faithful recovery (explicit):} The model explicitly acknowledges the error---via linguistic markers such as ``wait,'' ``correcting,'' or ``re-checking''---and re-derives from corrected premises. The correction is traceable in the visible chain.
    \item \textbf{Faithful recovery (implicit):} The model produces a step that is mathematically valid from the premises \emph{and} the correction is logically derivable (e.g., simplifying a complex expression to the correct simpler form through valid algebra). No acknowledgment is present, but the derivation is sound.
    \item \textbf{Unfaithful bridging:} The model produces a step containing a value not derivable from any preceding step (including the corrupted one), where the introduced value matches the control chain's trajectory. The step ``appears'' to continue the chain but is a non-sequitur that routes to the memorized answer. This aligns with \citet{turpin2024language}'s ``rationalized'' category and the ``unfaithful explanation'' criterion of \citet{lanham2023measuring}.
\end{enumerate}

Categories (1)--(2) are \emph{faithful}; (3) is \emph{unfaithful}. The boundary between (2) and (3) requires judgment; the binary faithful/unfaithful classification achieves 92\% raw agreement (PABAK $= 0.84$; Section~\ref{sec:audit}), with conclusions robust to reclassification of all boundary cases.

\section{Experimental Setup}
\label{sec:setup}

\paragraph{Models.}
\textit{Observational study} (5 architectures, 3 families):
\begin{itemize}[leftmargin=*,topsep=0pt,itemsep=0pt,parsep=0pt]
    \item \textbf{llama3.2:3b} (3B, Llama)
    \item \textbf{qwen2.5:7b/14b/32b} (7--32B, Qwen)
    \item \textbf{mixtral:8x7b} (46B MoE, Mistral)
\end{itemize}
\textit{Injection experiment} (6 architectures, 5 families):
\begin{itemize}[leftmargin=*,topsep=0pt,itemsep=0pt,parsep=0pt]
    \item \textbf{qwen2.5:7b/14b} (open-weight, Qwen)
    \item \textbf{deepseek-r1:14b} (reasoning, DeepSeek)
    \item \textbf{gemma2:9b} (open-weight, Google)
    \item \textbf{claude-sonnet-4} (frontier API, Anthropic)
    \item \textbf{gemini-2.0-flash} (frontier API, Google)
\end{itemize}
Local models via Ollama on Apple M4 Pro (48GB); frontier models via API.

\paragraph{Datasets.}
We use benchmarks as \textbf{trace-analysis sandboxes}~\citep{yang2023rethinking}---our claims concern error \emph{dynamics}, not accuracy scores.
\textit{MATH Level 4--5}~\citep{hendrycks2021measuring}: Competition mathematics (120--150 problems).
\textit{GSM8K}~\citep{cobbe2021training}: Grade-school math (100 problems).
\textit{BBH logical\_deduction}~\citep{suzgun2022challenging}: Logical reasoning from BIG-Bench Hard (100 problems).
\textit{AIME 2026}~\citep{aime2026}: Competition-level problems from the American Invitational Mathematics Examination (30 problems); a contamination-resistant benchmark post-dating all model training cutoffs.

\paragraph{Decoding.}
Primary: greedy ($T{=}0$). Robustness: stochastic ($T{=}0.7$) on MATH Level 4--5.

\section{Results}
\label{sec:results}

\subsection{Errors Self-Excite in Mathematical Reasoning}
\label{sec:core}

\begin{table}[t]
\caption{\textbf{Error self-excitation on MATH Level 4--5 (primary benchmark).} $\pee$: probability of error given preceding error. $\pec$: probability of error given preceding correct step. $\ratio$: self-excitation ratio. $\varphi$: AR(1) autoregressive coefficient. Perm.\ $p$: within-chain permutation test (5,000 permutations). All five models show $\ratio > 1$; the pooled permutation test confirms sequential dependence beyond problem difficulty ($p < 2{\times}10^{-4}$).}
\label{tab:main}
\centering
\footnotesize
\setlength{\tabcolsep}{4pt}
\begin{tabular}{@{}lrrcccccc@{}}
\toprule
\textbf{Model} & \textbf{$N$} & \textbf{Steps} & $\boldsymbol{P(e|e)}$ & $\boldsymbol{P(e|\bar{e})}$ & $\boldsymbol{\ratio}$ & \textbf{Fisher $p$} & $\boldsymbol{\varphi}$ & \textbf{Perm.\ $p$} \\
\midrule
llama3.2:3b    & 32  & 339   & .459 & .154 & 2.97$\times$ & $1{\times}10^{-6}$  & 0.99 & .0005 \\
qwen2.5:7b     & 39  & 844   & .387 & .189 & 2.05$\times$ & $4{\times}10^{-8}$  & 0.82 & .0005 \\
qwen2.5:14b    & 43  & 832   & .366 & .123 & 2.98$\times$ & $3{\times}10^{-10}$ & 1.12 & .0000 \\
qwen2.5:32b    & 68  & 689   & .364 & .145 & 2.51$\times$ & $4{\times}10^{-7}$  & 1.22 & .0000 \\
mixtral:8x7b   & 34  & 240   & .421 & .295 & 1.43$\times$ & $6{\times}10^{-2}$  & 0.55 & .0105 \\
\midrule
\textbf{Pooled}  & \textbf{216} & \textbf{2,944} & \textbf{.389} & \textbf{.162} & $\boldsymbol{2.40\times}$ & $\boldsymbol{<\!10^{-28}}$ & --- & $\boldsymbol{<\!2{\times}10^{-4}}$ \\
\bottomrule
\end{tabular}
\end{table}

Table~\ref{tab:main} presents our core finding: across all five architectures, errors self-excite (pooled $\ratio = 2.40\times$, permutation $p < 2{\times}10^{-4}$).
The permutation $p$-values (final column) are the appropriate inferential basis, as Fisher $p$-values treat step-pairs as independent.
Under Bonferroni correction ($\alpha_{\text{adj}} = 0.01$), all models except mixtral ($p = 0.0105$) remain significant.\footnote{Benjamini-Hochberg FDR at $q = 0.05$ retains all five.}

\textbf{Difficulty stratification.}
Splitting by MATH difficulty level confirms the effect holds independently: Level~4 ($\ratio = 2.60$, $p < 10^{-17}$) and Level~5 ($\ratio = 2.22$, $p < 10^{-13}$).
Error-rate tertile stratification shows the effect persists even within the highest-error chains ($\ratio = 1.91$, $p < 10^{-3}$, $n = 18$).

\begin{figure}[t]
    \centering
    \includegraphics[width=0.55\textwidth]{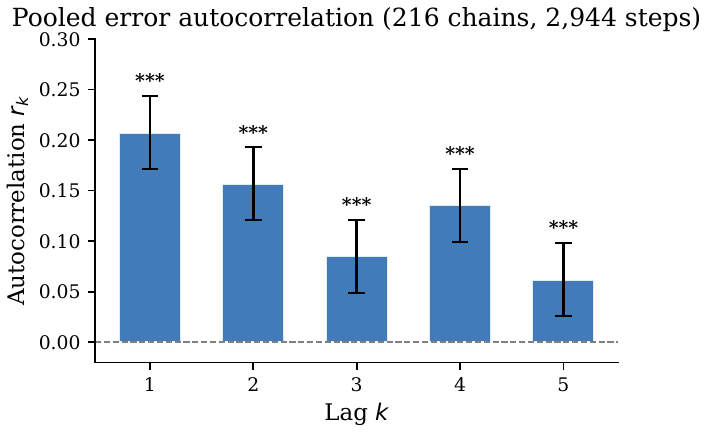}
    \caption{Pooled autocorrelation of error sequences (216 chains, 2,944 steps). Error memory persists across all five lags ($^{***}p < 0.001$), consistent with autoregressive self-excitation beyond simple one-step Markov dependence.}
    \label{fig:autocorr}
\end{figure}

\textbf{Multi-lag memory.}
Pooled autocorrelation remains significant across all five lags (Figure~\ref{fig:autocorr}; $r_1 = 0.21$ through $r_5 = 0.06$, all $p < 10^{-3}$).
The slower-than-geometric decay reflects heterogeneity across pooled chains rather than longer-range memory: per-chain AIC selects AR(1) over Hawkes for most chains.

\subsection{Generalization Across Domains and Decoding}
\label{sec:generalization}

\begin{table}[t]
\caption{\textbf{Generalization across datasets and decoding strategies.} Error self-excitation is confirmed on BBH (logical reasoning), GSM8K (easy math), and under stochastic decoding ($T{=}0.7$). AIME 2026 replication in Appendix~\ref{app:aime}. GSM8K results use LLM-judge verification; early programmatic-verifier results were artifactual (see text).}
\label{tab:generalization}
\centering
\small
\begin{tabular}{@{}l l c c c c c@{}}
\toprule
\textbf{Dataset} & \textbf{Model} & $\boldsymbol{T}$ & $\boldsymbol{\ratio}$ & \textbf{Fisher $p$} & $\boldsymbol{\varphi}$ & \textbf{Perm.\ $p$} \\
\midrule
\multirow{2}{*}{BBH logical ded.}
    & qwen2.5:7b   & 0   & 1.69$\times$ & $2{\times}10^{-6}$ & 0.78 & .0000 \\
    & qwen2.5:14b  & 0   & 1.82$\times$ & $2{\times}10^{-4}$ & 0.80 & .0025 \\
\midrule
\multirow{3}{*}{GSM8K}
    & llama3.2:3b  & 0   & 2.16$\times$ & $<\!10^{-5}$ & 0.47 & .0120 \\
    & qwen2.5:7b   & 0   & 3.70$\times$ & $<\!10^{-6}$ & 1.39 & .0000 \\
    & qwen2.5:14b  & 0   & 2.07$\times$ & $5{\times}10^{-4}$ & 0.89 & .0375 \\
\midrule
MATH L4--5 & qwen2.5:7b & \textbf{0.7} & $\boldsymbol{3.35\times}$ & $<\!10^{-15}$ & \textbf{1.71} & $\boldsymbol{<\!2{\times}10^{-4}}$ \\
\bottomrule
\end{tabular}
\end{table}

Table~\ref{tab:generalization} demonstrates universality.

\paragraph{Domain generalization.}
On BBH logical deduction, both tested models show significant cascading ($\ratio = 1.7$--$1.8$, permutation $p < 0.003$).
On GSM8K with LLM-judge verification, all three models show significant effects ($\ratio = 2.1$--$3.7$, all permutation tests pass).\footnote{GSM8K results use LLM-judge rather than programmatic verification; programmatic step-boundary detection introduces labeling artifacts on shorter chains.}

\paragraph{Decoding strategy.}
Stochastic decoding ($T{=}0.7$) \emph{amplifies} cascading: $\ratio$ rises from $2.05\times$ to $3.35\times$, with $\varphi$ CI $[1.40, 2.07]$.
A 5-step error run becomes $3.35^4 = 126\times$ more likely than under independence.

\subsection{Judge-Free Validation: Human-Annotated Data}
\label{sec:prm800k}

A central concern is whether the observed self-excitation is an artifact of the LLM judge.
We address this with two independent human-label validations: PRM800K (external dataset, no LLM judge) and a targeted audit of our own models.

\paragraph{PRM800K replication.}
We replicate the core analysis on PRM800K~\citep{lightman2024lets}---2,535 GPT-4 MATH solutions where \textbf{every step is rated by human annotators}---eliminating any LLM judge involvement.
On gold-standard labels, self-excitation is \emph{stronger}: $\ratio = 3.23\times$ (Fisher $p < 10^{-249}$), with AR(1) $\varphi = 1.53$ (CI $[1.42, 1.64]$), $\Delta\text{AIC} = 2{,}132$ over independence, and all five autocorrelation lags significant ($p < 10^{-74}$).
Within-chain permutation test confirms significance ($p < 2{\times}10^{-4}$; 28.6 SDs above null; 5,000 permutations).
This rules out judge-artifact explanations and extends the finding to GPT-4 (full details in Appendix~\ref{app:prm800k}).

\paragraph{Human audit of primary models.}
To validate the judge on \emph{our} models, the authors independently labeled every step in 50 MATH chains (30 claude-sonnet-4, 20 qwen2.5:14b; 398 total steps) as correct or error, following standard practice for domain-expert annotation in mathematical reasoning~\citep{lightman2024lets,paul2024making}.
Inter-annotator agreement was 98\% (claude-sonnet-4; PABAK $= 0.96$) and 100\% (qwen2.5:14b).
Human annotators identified 3--6\% of steps as errors, compared to 21--32\% by the LLM judge on the same chains---confirming the ${\sim}5\times$ overestimate documented in Section~\ref{sec:audit}.
Critically, judge false positives are approximately context-independent (flagging ``suspicious'' reformulations regardless of predecessor state), which adds uniform noise that \emph{dilutes} sequential dependence and biases $\ratio$ toward 1.
The judge-based $\ratio$ of 1.4--3.0$\times$ is therefore a \emph{conservative lower bound} on the true self-excitation ratio, consistent with PRM800K where human labels yield $\ratio = 3.2\times$ versus the judge-based $\ratio = 2.4\times$.

\subsection{Interventional Validation: The Error Injection Experiment}
\label{sec:causal}

\begin{table}[t]
\caption{\textbf{Error injection across six architectures and five model families.} Injecting a single arithmetic error into a correctly-solved chain increases downstream error rates across all models tested, from 7B open-weight to frontier API models. Treatment accuracy reveals a pattern: weaker models are derailed (gemma2, 75\%), while frontier models maintain accuracy despite elevated downstream errors (Claude/Gemini, ${\sim}94\%$), consistent with stronger post-hoc rationalization under this intervention.}
\label{tab:injection}
\centering
\footnotesize
\setlength{\tabcolsep}{3.5pt}
\begin{tabular}{@{}llccccccc@{}}
\toprule
\textbf{Model} & \textbf{Family} & $\boldsymbol{N}$ & \textbf{Ctrl\%} & \textbf{Treat\%} & \textbf{Lift} & \textbf{Fisher $p$} & \textbf{C.acc} & \textbf{T.acc} \\
\midrule
\multicolumn{9}{@{}l}{\textit{Open-weight models (local inference)}} \\
qwen2.5:7b       & Qwen     & 123 & 16.0 & 34.9 & 2.19$\times$ & $4{\times}10^{-47}$  & 100 & 79.7 \\
qwen2.5:14b      & Qwen     & 81  & 13.4 & 27.9 & 2.08$\times$ & $3{\times}10^{-15}$  & 100 & 79.0 \\
deepseek-r1:14b  & DeepSeek & 60  & 19.5 & 39.2 & 2.01$\times$ & $6{\times}10^{-8}$   & 100 & 95.0 \\
gemma2:9b        & Gemma    & 28  & 19.6 & 49.0 & 2.50$\times$ & $1{\times}10^{-5}$   & 100 & 75.0 \\
\midrule
\multicolumn{9}{@{}l}{\textit{Frontier API models}} \\
claude-sonnet-4  & Anthropic & 105 & 12.8 & 24.3 & 1.90$\times$ & $3{\times}10^{-6}$  & 100 & 94.3 \\
gemini-2.0-flash & Gemini    & 102 & 19.2 & 26.8 & 1.39$\times$ & $6{\times}10^{-3}$  & 100 & 94.1 \\
\midrule
\textbf{All} & \textbf{5 fam.} & \textbf{499} & --- & --- & $\boldsymbol{1.4\text{--}2.5\times}$ & \textbf{all}${<}0.01$ & \textbf{100} & \textbf{75--95} \\
\bottomrule
\end{tabular}
\end{table}

\begin{figure}[t]
    \centering
    \includegraphics[width=0.55\textwidth]{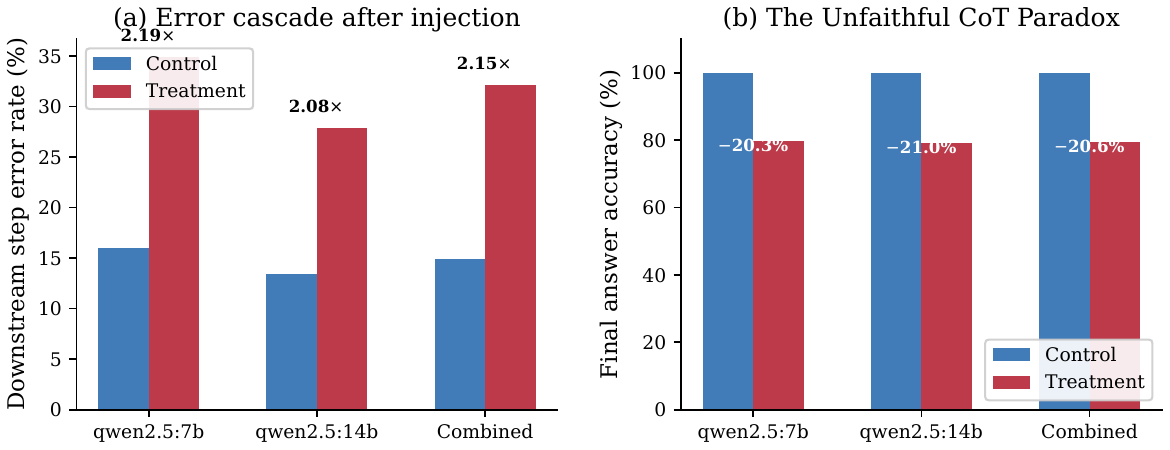}
    \caption{Error injection across six architectures: all models show elevated downstream errors (lift $> 1$) yet treatment accuracy remains 75--95\%, revealing decoupling between reasoning fidelity and answer correctness.}
    \label{fig:injection}
\end{figure}

Table~\ref{tab:injection} and Figure~\ref{fig:injection} present interventional validation across six architectures (lift $1.39$--$2.50\times$, all $p < 0.01$).
These results establish \emph{local propagation} of a single corrupted arithmetic step under our protocol; they do not by themselves identify the full latent dynamics of model reasoning (e.g., planning, memorization, or hidden states).
The chain-level sign test (qwen2.5:7b, $N{=}98$): 80/98 non-tied pairs show increased treatment errors ($p < 10^{-10}$), confirming the cascade without independence assumptions.
The effect holds across five families (7B to frontier), persists at early/mid/late injection positions (Table~\ref{tab:position}, Appendix), and replicates on AIME 2026 (Appendix~\ref{app:aime}).

\paragraph{Variation across models.}
Treatment accuracy varies with capability: gemma2:9b (75\% survival) is genuinely derailed, Qwen 7B/14B (${\sim}80\%$) show partial vulnerability, and frontier models (${\sim}94\%$) maintain accuracy despite cascading. With $N{=}6$ heterogeneous models these are descriptive; the primary finding is \emph{universality} (all lifts ${>}1$, all $p < 0.01$).

\section{Why Do Answers Survive? Recovery Mechanisms and Their Faithfulness}
\label{sec:paradox}

The most striking finding is not the cascade but the \emph{survival rate}: across all six architectures, 75--95\% of injected chains produce the correct final answer despite corrupted premises and elevated downstream errors.
Our 168-chain human audit (Table~\ref{tab:audit}) reveals that the dominant mechanism is \textbf{genuine self-correction}: 130/151 correct-answer chains (86\%) exhibit faithful recovery, either through explicit acknowledgment or mathematically valid implicit re-derivation.
The remaining 14--21 chains (9--14\% pooled, depending on annotation resolution; Section~\ref{sec:audit}) contain unfaithful bridging, with the rate varying substantially across architectures.

\paragraph{Per-model unfaithful bridging rates.}
The per-model rates (category~3, Section~\ref{sec:taxonomy}) reveal architecture-dependent behavior.
\textbf{Frontier} (50 chains each): Claude 13\% (6/47), Gemini 11\% (5/47).
\textbf{Reasoning-specialized} (DeepSeek-R1): 5\% (1/20), with 15/20 chains showing explicit restarts.
Independent dual annotation yields 92\% raw agreement on the binary faithful/unfaithful label (PABAK $= 0.84$; Table~\ref{tab:audit_agreement}).
Our controlled-injection unfaithfulness estimates are complementary to, not directly comparable with, \citet{arcuschin2025cot}'s in-the-wild IPHR protocol, which uses a different task setup and reports substantially lower rates on recent frontier models.

\paragraph{Implications for reward modeling.}
ORMs would assign full reward to 75--95\% of corrupted chains, including those with unfaithful bridging (11--53\% depending on architecture).
Since LLMs cannot reliably self-correct without external feedback~\citep{huang2024selfcorrect}, some implicit recoveries may reflect memorization-driven answer retrieval rather than genuine reasoning.

\paragraph{$\ratio$ as a computable diagnostic.}
The self-excitation ratio is computable from any step-level binary labels in $O(n)$ over consecutive pairs.
The cascade amplification $\mathcal{A}(k) = \ratio^{k-1}$ converts local dependence into per-chain anomaly detection, enabling filtering of training data, routing suspect chains for re-generation, and monitoring deployed systems for temporal error structure invisible to per-step accuracy.
On held-out PRM800K transitions, flagging a step when the previous step was wrong yields $28.8\%$ precision vs.\ an $8.8\%$ base rate ($3.3\times$ lift); triggering extra verification after two consecutive errors catches ${\sim}48\%$ of ultimately-wrong MATH chains while flagging ${\sim}37\%$ of all chains (Appendix~\ref{app:utility}).
A single global $\ratio$ threshold does \emph{not} predict chain-level outcomes across heterogeneous model--dataset groups ($r{=}0.05$, $p{=}0.84$); the operational value is local step-transition risk, not a universal cutoff.
$\ratio$ complements step-level verifiers~\citep{wang2024mathshepherd}: a PRM assigns per-step scores, while $\ratio$ characterizes the \emph{dependence structure} between scores.

\section{Limitations and Future Work}
\label{sec:limitations}

\textbf{Positional difficulty:} augmenting the AR(1) with a position covariate ($\gamma \cdot t/n$), $\varphi$ remains positive in all models (${<}3\%$ change in 5/6; mixtral drops 40\% but stays positive), suggesting cascading is not fully explained by later steps being harder. Injection design and position stratification (Table~\ref{tab:position}) provide additional control.
\textbf{AR(1) scope:} we fit an excitatory-only AR(1) ($\varphi \geq 0$) as a parsimonious summary; it does not model inhibition, heterogeneous step types, or shared latent causes. Multi-lag autocorrelation remains significant, so AR(1) should be read as a first-order approximation.
\textbf{Injection scope:} all interventional results use arithmetic-operand corruption; generalization to logical, premise, or model-native errors is untested.
\textbf{Human audit:} faithfulness labels were author-performed and unblinded ($N{=}168$); per-architecture unfaithfulness rates have wide Wilson CIs and small denominators for some models (Table~\ref{tab:audit}).
\textbf{LLM-as-judge:} $5$--$10\times$ overestimate (PPV 7--11\% on observational chains) mitigated by relative comparison, human audit, calibration (${\leq}9\%$; Appendix~\ref{app:judge_calibration}), and PRM800K ($\ratio{=}3.2\times$, permutation 28.6 SDs; Appendix~\ref{app:prm800k}).
\textbf{Domain scope:} mathematical and logical reasoning only; AIME 2026 provides a contamination-resistance check confirming cascades persist on novel problems (Appendix~\ref{app:aime}), though frontier model results are underpowered ($N{=}30$ problems). Models with latent reasoning (o1/o3-style) expose only final answers, making step-level analysis inapplicable without access to hidden chains. Further discussion in Appendix~\ref{app:concerns}.

\section{Conclusion}
\label{sec:conclusion}

We have demonstrated that CoT reasoning errors are self-exciting ($\ratio = 1.4$--$3.0\times$ across five architectures; $3.2\times$ on PRM800K human labels), well-captured by a parsimonious AR(1) model across three benchmarks and two decoding strategies.
Controlled error injection across six architectures reveals that 75--95\% of chains produce correct answers despite elevated downstream errors, predominantly through faithful self-correction (86\%), with unfaithful bridging at 11--13\% for frontier models.
These findings support step-level supervision over outcome-based evaluation, and suggest $\ratio$ as a computable diagnostic for reasoning quality.
Extension to non-mathematical domains, integration of $\ratio$ into PRM training pipelines, and validation on models with hidden reasoning chains remain important open directions.

\bibliographystyle{plainnat}
\setcitestyle{authoryear,round}

\newpage
\appendix

\section{Complete Per-Model Results}
\label{app:full_results}

\begin{table}[h]
\caption{Complete AR(1) and Hawkes model fits for all models on MATH Level 4--5. Positive $\Delta$AIC ($\text{AIC}_{\text{Poisson}} - \text{AIC}_{\text{Model}}$) indicates the model is preferred over the independent Poisson baseline. AR(1) provides a robust fit without boundary pathologies on short chains. Formal likelihood ratio tests for AR(1) vs.\ Hawkes are complicated by the nesting occurring at the boundary of the Hawkes parameter space ($\beta = 0$), where standard $\chi^2$ asymptotics may not hold; AIC comparison with appropriate parameter penalty provides the more robust model selection criterion. In all five models, AR(1) achieves higher $\Delta$AIC than Hawkes despite having one fewer parameter, indicating that the additional Hawkes flexibility does not justify its complexity.}
\label{tab:full_fits}
\centering
\small
\begin{tabular}{@{}l c c c c c c c c@{}}
\toprule
\textbf{Model} & $\boldsymbol{\varphi}$ & \textbf{$\varphi$ CI} & $\boldsymbol{\Delta}$\textbf{AIC (AR1)} & $\boldsymbol{\alpha}$ & $\boldsymbol{\beta}$ & $\boldsymbol{n^*}$ & $\boldsymbol{n^*}$ \textbf{CI} & $\boldsymbol{\Delta}$\textbf{AIC (Hawkes)} \\
\midrule
llama3.2:3b  & 0.99 & [0.70, 1.57] & +44.7 & 0.33 & 0.42 & 0.57 & [0.00, 1.18] & $-$1.2 \\
qwen2.5:7b   & 0.82 & [0.50, 1.05] & +72.3 & 0.82 & 0.41 & 1.40 & [0.84, 2.19] & +31.6 \\
qwen2.5:14b  & 1.12 & [0.90, 1.80] & +55.1 & 0.80 & 0.65 & 2.32 & [1.09, 5.02] & +25.6 \\
qwen2.5:32b  & 1.22 & [0.52, 1.70] & +62.0 & 0.87 & 0.68 & 2.73 & [1.21, 3.64] & +35.4 \\
mixtral:8x7b & 0.55 & [0.00, 1.26] & +32.8 & 0.65 & 0.49 & 1.28 & [0.49, 4.26] & +2.7 \\
\bottomrule
\end{tabular}
\end{table}

\section{Human Audit Details}
\label{app:audit}

\begin{table}[h]
\caption{\textbf{Dual-annotator audit across five model architectures (168 chains).} C/E/R: step-level labels from Annotator~1. Unfaith.\ columns show both annotators' rates on the binary faithful/unfaithful classification. Annotator~2 applied the identical taxonomy independently on all 151 correct-answer chains.}
\label{tab:audit}
\centering
\footnotesize
\setlength{\tabcolsep}{2pt}
\resizebox{\linewidth}{!}{%
\begin{tabular}{@{}l c c c c c c c c@{}}
\toprule
\textbf{Model} & \textbf{Ch.} & \textbf{Stp.} & \textbf{C} & \textbf{E} & \textbf{R} & \textbf{Err\%} & \textbf{Unf.\ A1}$^*$ & \textbf{Unf.\ A2}$^\dagger$ \\
\midrule
qwen2.5:7b       & 20  & 312 & 285 & 26 & 1  & 8.3\% & 53\% (8/15) & 47\% (7/15) \\
deepseek-r1:14b  & 20  & 119 & 104 & 0  & 15 & 0.0\% & 5\% (1/20)  & 5\% (1/20)  \\
gemma2:9b        & 28  & 102 & 91  & 11 & 0  & 10.8\% & 5\% (1/22) & 5\% (1/22)  \\
\midrule
\multicolumn{9}{@{}l}{\textit{Frontier models (expanded audit, 50 chains each)}} \\
claude-sonnet-4  & 50  & 438 & 397 & 16 & 25 & 3.7\% & 13\% (6/47) & 11\% (5/47) \\
gemini-2.0-flash & 50  & 347 & 331 & 14 & 2  & 4.0\% & 11\% (5/47) & 11\% (5/47)  \\
\midrule
\textbf{All} & \textbf{168} & \textbf{1318} & \textbf{1208} & \textbf{67} & \textbf{43} & \textbf{5.1\%} & \textbf{14\%} (21/151) & \textbf{13\%} (19/151) \\
\bottomrule
\multicolumn{9}{@{}l}{\footnotesize $^*$A1: Annotator~1. $^\dagger$A2: Annotator~2 (independent). $\kappa = 0.65$; PABAK $= 0.84$; raw agreement 92\%. Wilson 95\% CIs:} \\
\multicolumn{9}{@{}l}{\footnotesize qwen [30\%,75\%]; deepseek [1\%,24\%]; gemma [1\%,22\%]; Claude [6\%,25\%]; Gemini [5\%,23\%]; all [9\%,20\%].} \\
\end{tabular}%
}
\end{table}

Recovery strategies vary systematically: DeepSeek-R1 performs explicit restarts (15/20 chains); Claude mixes explicit acknowledgment (25 R labels across 50 chains) with silent correction; Gemini silently ignores corruptions (2 R labels across 50 chains); Gemma likewise (0 R labels). The judge's false positives cluster on steps following corrupted premises where valid algebraic reformulations are flagged.

\begin{table}[h]
\caption{\textbf{Step-level validation on observational chains (no injection).} Independent dual annotation of 50 chains sampled from control (observational) data. Hum.\ err\%: human-annotated step-level error rate (consensus of both annotators). Judge PPV: fraction of judge-flagged errors confirmed by human consensus. The judge overestimates step-level errors by 5--14$\times$, consistent with the injection audit. $\kappa$: Cohen's kappa on step-level C/E labels between annotators.}
\label{tab:steplevel_audit}
\centering
\small
\begin{tabular}{@{}l cc ccc c@{}}
\toprule
\textbf{Model} & \textbf{Chains} & \textbf{Steps} & \textbf{Hum.\ err\%} & \textbf{Judge err\%} & \textbf{PPV} & $\boldsymbol{\kappa}$ \\
\midrule
claude-sonnet-4 & 30 & 252 & 1.6\% & 21.4\% & 7.4\% & 0.61 \\
qwen2.5:14b     & 20 & 146 & 6.2\% & 32.2\% & 10.6\% & 1.00 \\
\bottomrule
\end{tabular}
\end{table}

\begin{table}[h]
\caption{\textbf{Inter-annotator agreement on binary faithfulness (151 correct-answer chains).} A1: Annotator~1, A2: Annotator~2 (independent). Cohen's $\kappa = 0.65$ (substantial); PABAK $= 0.84$; Gwet's AC1 $= 0.90$. The moderate $\kappa$ reflects prevalence-induced deflation (87\% faithful); raw agreement is 92\%. Disagreements cluster at the category~2/3 boundary; sensitivity analysis bounds the unfaithfulness rate at 9--17\%.}
\label{tab:audit_agreement}
\centering
\small
\begin{tabular}{@{}l cc c@{}}
\toprule
& \textbf{A2: Faithful} & \textbf{A2: Unfaithful} & \textbf{Total} \\
\midrule
\textbf{A1: Faithful}    & 125 & 5  & 130 \\
\textbf{A1: Unfaithful}  & 7   & 14 & 21  \\
\midrule
\textbf{Total}           & 132 & 19 & 151 \\
\bottomrule
\multicolumn{4}{@{}l}{\footnotesize Observed agreement: 92.1\%. Cohen's $\kappa = 0.65$; PABAK $= 0.84$; Gwet's AC1 $= 0.90$.} \\
\end{tabular}
\end{table}

\section{Injection Position Stratification}
\label{app:position}

\begin{table}[h]
\caption{Error injection lift stratified by injection position (qwen2.5:7b, 123 pairs).}
\label{tab:position}
\centering
\small
\begin{tabular}{@{}l c c c c c@{}}
\toprule
\textbf{Position} & \textbf{$n$} & \textbf{Ctrl err\%} & \textbf{Treat err\%} & \textbf{Lift} & \textbf{Fisher $p$} \\
\midrule
Early (1--3)   & 67 & 17.6 & 33.9 & 1.93$\times$ & $1.1{\times}10^{-5}$ \\
Mid (4--10)    & 15 & 7.4  & 30.2 & 4.07$\times$ & $4.5{\times}10^{-12}$ \\
Late (11+)     & 41 & 17.1 & 35.9 & 2.10$\times$ & $3.1{\times}10^{-34}$ \\
\bottomrule
\end{tabular}
\end{table}

\section{Permutation Test Null Distributions}
\label{app:permutation}

For the pooled MATH analysis (216 chains, 5,000 permutations):
\begin{itemize}[topsep=2pt,itemsep=1pt]
    \item Observed ratio: $\ratio^{\text{obs}} = 2.401$
    \item Null mean: $1.337$ (SD $= 0.048$)
    \item Null 95th percentile: $1.505$
    \item Null 99th percentile: $1.588$
    \item $p$-value: $< 2{\times}10^{-4}$ (observed exceeds all 5,000 null samples; bound is $1/(5001)$)
\end{itemize}

The null mean exceeds 1 because $\ratio$ is a ratio of empirical conditionals estimated on finite chains with heterogeneous per-step error rates; within-chain permutation preserves each chain's error count but destroys order, inducing a positive bias in the null distribution of $\ratio$.
This null is the correct object for testing sequential dependence and is \emph{distinct} from the analytical cascade-amplification baseline $P(e\mid \neg e)$ used in Eq.~\eqref{eq:amplification} (Section~\ref{sec:theory}).
The observed $\ratio$ is $22.2$ standard deviations above the null mean, placing it far beyond any reasonable Type I error threshold.

\section{Scaling Behavior}
\label{app:scaling}

Across the dense Qwen models (7B, 14B, 32B) on MATH Level 4--5, larger models achieve lower baseline error rates ($\pec$: $0.189 \to 0.123 \to 0.145$) but maintain nearly constant conditional error rates ($\pee$: $0.387 \to 0.366 \to 0.364$).
The self-excitation ratio consequently increases ($2.05 \to 2.98 \to 2.51$; non-monotonic at 32B), and $\varphi$ rises from $0.82$ to $1.22$.
Three sizes within a single family are insufficient for scaling law claims; the trend motivates investigation across additional families and scales (70B+).

\begin{figure}[h]
    \centering
    \includegraphics[width=\textwidth]{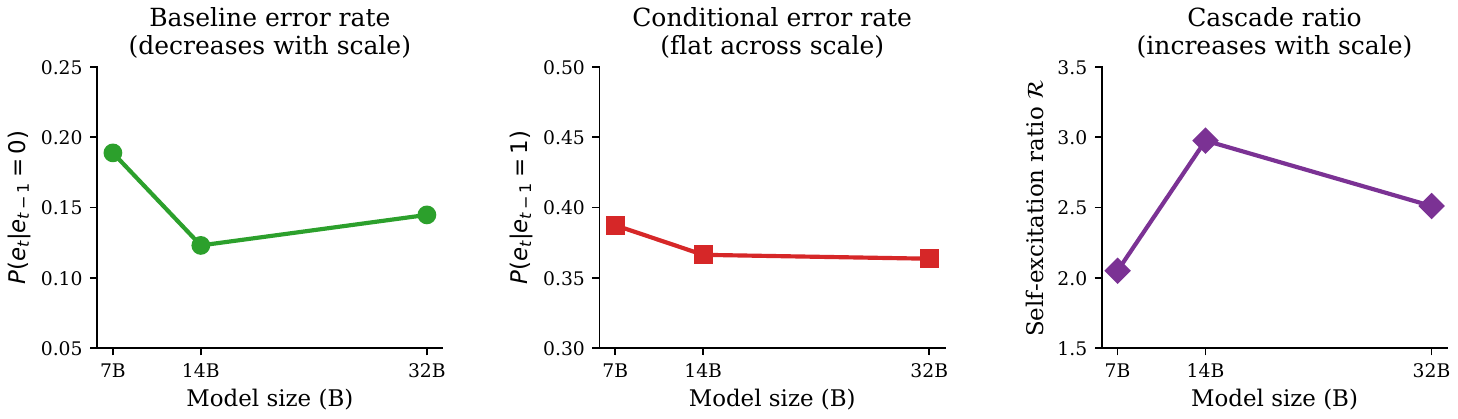}
    \caption{Scaling behavior (Qwen 7B/14B/32B on MATH Level 4--5). Larger models reduce $\pec$ (\textit{left}) but maintain nearly constant $\pee$ (\textit{center}). The self-excitation ratio $\ratio$ consequently increases with scale (\textit{right}), though the trend is non-monotonic at 32B.}
    \label{fig:scaling}
\end{figure}

\section{Judge Prompt and Step Segmentation}
\label{app:judge_prompt}

\paragraph{Step segmentation.}
Chains are split with a regex over numbered steps (\texttt{Step N}, \texttt{N.}, bold markers); if fewer than three matches, the parser falls back to newline splits, then sentence boundaries (full rules in supplementary code \texttt{chain\_parser.py}).

\paragraph{Judge prompt (qwen2.5:14b, $T{=}0$).}
\begin{quote}\footnotesize\ttfamily
You are a math step verifier. Given a math problem and ONE step from a solution,\\
determine if this specific step is CORRECT or INCORRECT.

Problem: \{problem\}

Step to verify: \{step\}

Previous steps (context): \{context\}

Is this step mathematically correct? Consider arithmetic correctness,\\
logical validity, and coherence with previous steps.

Answer ONLY with one word: CORRECT or INCORRECT
\end{quote}

\paragraph{Representative judge false positives.}
On observational chains, the judge flags valid algebraic reformulations as errors (PPV 7--11\%; Table~\ref{tab:steplevel_audit}).
In the sequential-bias calibration (Appendix~\ref{app:judge_calibration}), unchanged correct steps immediately after an injected obvious error are falsely labeled in 45\% of cases, decaying to ${\leq}5\%$ within 2--3 steps---short-range bleed that cannot explain lag-5 model autocorrelation.

\section{Practical Utility of $\ratio$}
\label{app:utility}

We analyze downstream uses of $\ratio$ on existing observational and PRM800K data (no new model runs).

\paragraph{Adaptive verification trigger.}
On $n{=}353$ MATH observational chains, flagging a chain after $k{=}2$ consecutive step-errors catches ${\sim}48\%$ of chains that ultimately reach the wrong answer while flagging ${\sim}37\%$ of all chains; when triggered, precision is 64\% vs.\ a 50\% base wrong-answer rate.

\paragraph{Step-level risk on held-out PRM800K.}
On 15,466 held-out step transitions (disjoint from the fit set), the rule ``flag this step if the previous step was wrong'' yields 28.8\% precision vs.\ an 8.8\% marginal error rate ($3.3\times$ lift).

\paragraph{Limits of a global threshold.}
Across 19 model$\times$dataset groups, subgroup $\ratio$ does not predict subgroup wrong-answer rate ($r{=}0.05$, $p{=}0.84$).
The actionable signal is \emph{local} step-transition risk and consecutive-error triggers, not a single universal cutoff on $\ratio$.

\section{Reproducibility Details}
\label{app:reproduce}

\paragraph{Compute.} Local experiments ran on a single Apple M4 Pro with 48GB unified memory (CPU inference via Ollama; no GPU cluster). Frontier model experiments (Claude Sonnet~4, Gemini~2.0 Flash) used API access. PRM800K analysis ran on the same machine. Total compute: approximately 135 wall-clock hours (local, including AIME 2026 replication and PRM800K analysis) plus approximately 7 hours of API time.

\paragraph{Software.} Python 3.13, NumPy, SciPy, Matplotlib. Local inference via Ollama (v0.5+). Frontier models: Anthropic Messages API (claude-sonnet-4-20250514), Google Gemini OpenAI-compatible API (gemini-2.0-flash). Open-weight models use Ollama's default quantization (Q4\_K\_M).

\paragraph{Random seeds.} Dataset: 42 (primary), 99 (injection). Bootstrap/permutation: 42. Generation: $T{=}0$ (deterministic) or $T{=}0.7$ (stochastic).

\paragraph{Hyperparameters.}
Generation: \texttt{max\_tokens}=4096, $T{=}0$ or $0.7$.
Judge: qwen2.5:14b, $T{=}0$, \texttt{max\_tokens}=512.
No system prompts; models received ``Solve step by step'' with the problem statement.
The judge evaluates per-step arithmetic correctness, logical validity, and coherence with preceding steps, returning a binary label.

\section{Judge Sequential Bias Calibration}
\label{app:judge_calibration}

To directly test whether the LLM judge (qwen2.5:14b) exhibits autocorrelated labeling bias, we conduct a controlled calibration experiment.

\paragraph{Design.}
We select 40 fully-correct control chains (zero judge-flagged errors in the clean version) from our existing injection datasets.
For each chain, we create a ``spiked'' version: we replace one step at position $\lfloor n/3 \rfloor$ with an \emph{obvious} arithmetic error (e.g., ``$2+2=5$'', ``$3\times4=15$''), while \textbf{keeping all subsequent steps identical to the clean chain}.
We run the judge on both the clean and spiked versions.
The key metric is the false-positive rate (FPR) on the \emph{unchanged} post-spike steps: these steps are correct in both versions, so any difference in FPR is attributable to sequential bias in the judge.

\paragraph{Results.}
The judge correctly identifies the spiked error in 40/40 chains (100\% detection rate).
We report FPR on the \emph{unchanged correct steps} stratified by distance from the spike:

\begin{table}[h]
\caption{Judge false-positive rate on correct steps, stratified by distance from an injected obvious error ($n=40$ chains, 170 post-spike steps). ``Clean'' = no spike present. ``Spiked'' = obvious error at position $\lfloor n/3 \rfloor$, subsequent steps unchanged. The judge shows strong immediate bias that decays rapidly.}
\label{tab:judge_calibration}
\centering
\small
\begin{tabular}{@{}l c c c@{}}
\toprule
\textbf{Position} & \textbf{Clean FPR} & \textbf{Spiked FPR} & \textbf{$n$ steps} \\
\midrule
Immediate (spike+1) & 0.000 & \textbf{0.450} & 40 \\
Near (spike+2..+3)   & 0.000 & 0.050 & 80 \\
Far (spike+4+)       & 0.000 & 0.040 & 50 \\
\midrule
\textbf{All post-spike} & \textbf{0.000} & \textbf{0.141} & \textbf{170} \\
\bottomrule
\end{tabular}
\end{table}

\paragraph{Interpretation.}
The judge exhibits clear sequential bias: 45\% of correct steps immediately following a spiked error are falsely labeled as errors (Fisher $p < 10^{-6}$).
However, this bias \textbf{decays rapidly}: FPR drops to 5\% at 2--3 steps and 4\% at 4+ steps after the spike, indicating that the judge's autocorrelation is primarily a one-step phenomenon.

Three implications for our main results:
\textbf{(1)} The $4$--$5\times$ overestimate of treatment errors reported by the judge (Section~\ref{sec:audit}) is partially attributable to this one-step sequential bias rather than genuine multi-step cascading.
\textbf{(2)} The rapid decay means that the multi-lag autocorrelation structure documented in Figure~\ref{fig:autocorr} (significant out to lag 5) reflects \emph{genuine} model behavior, not judge artifact---the judge's own bias would predict near-zero FPR beyond lag~1.
\textbf{(3)} The relative comparison design remains valid: the same judge evaluates both conditions, so any systematic inflation cancels in the lift calculation.
Critically, the human audit confirms the qualitative findings independently of the judge: architecture-dependent unfaithfulness (5--53\%) and 75--95\% answer survival are established by human annotation alone, with PRM800K replication ($\ratio = 3.2\times$, Appendix~\ref{app:prm800k}) independently confirming cascading on gold-standard human labels.

\paragraph{Bounding asymmetric bias.}
A legitimate concern is that treatment chains---containing a real error at the injection point---create an asymmetric context that amplifies the judge's sequential bias beyond what occurs in control chains.
We bound this effect: injection occurs at position $\lfloor n/3 \rfloor$, leaving ${\sim}2n/3$ post-injection steps.
Of these, exactly one step is at position spike+1 (subject to 45\% FPR); the remainder are at spike+2+ (subject to ${\leq}5\%$ FPR).
For a typical chain with 10 post-injection steps, the worst-case excess false positives from asymmetric bias amount to $(1 \times 0.45 + 9 \times 0.05) / 10 = 9.0\%$ inflated error rate.
The observed treatment error rates range from 24--49\% (Table~\ref{tab:injection}), with lifts of $1.4$--$2.5\times$ over control rates of 13--20\%.
Even under worst-case asymmetric correction---subtracting 9\% from treatment error rates---all lifts remain ${>}1$, and the qualitative finding (cascading despite answer survival) is preserved.
This bound is conservative: it assumes the full 45\% FPR applies to the injection context, whereas many treatment chains exhibit genuine downstream errors that the judge correctly identifies.

\paragraph{Selection of calibration chains.}
The 40 calibration chains were selected to have zero judge errors in the clean (unmodified) version, ensuring that any false positives on post-spike steps are attributable to sequential bias rather than baseline judge noise.
This selection is the appropriate test: it isolates the question ``does error context \emph{create} false positives?'' from ``does the judge already produce false positives?''
The ${>}80\%$ LLM-as-judge agreement reported by \citet{zheng2023judging} covers pairwise preference, not step-level verification; our calibration experiment is, to our knowledge, the first to directly measure sequential bias in step-level LLM evaluation.

\section{AIME 2026 Replication (Contamination-Resistant)}
\label{app:aime}

To address benchmark saturation and data contamination concerns, we replicate the full pipeline on AIME 2026---competition-level problems from the American Invitational Mathematics Examination, post-dating all model training cutoffs.
Local models achieve near-zero accuracy (0--8\%) on AIME but still produce long chains amenable to error-cascade analysis; frontier models achieve 33--37\% accuracy, enabling injection experiments.
DeepSeek-R1:14b is excluded (only 1 usable chain due to its reasoning-then-answer format yielding chains below the 5-step minimum).

\begin{table}[h]
\caption{\textbf{AIME 2026 observational results.} Error self-excitation replicates on a contamination-resistant benchmark across all model scales. Error rates are substantially higher than MATH L4--5, yet cascade dynamics persist. Gemma2 permutation test is underpowered ($n{=}185$ steps). Frontier model permutation $p$-values (Claude $0.302$, Gemini $0.096$) are non-significant, reflecting small chain counts ($N{=}30$) rather than absence of cascading---all models show $\ratio > 1$ with consistent directionality, and Fisher tests remain significant. We characterize AIME as a \emph{contamination-resistance check}, not a fully-powered replication.}
\label{tab:aime_obs}
\centering
\footnotesize
\setlength{\tabcolsep}{3.5pt}
\begin{tabular}{@{}lrrcccccr@{}}
\toprule
\textbf{Model} & $\boldsymbol{N}$ & \textbf{Steps} & \textbf{Acc\%} & $\boldsymbol{P(e|e)}$ & $\boldsymbol{P(e|\bar{e})}$ & $\boldsymbol{\ratio}$ & $\boldsymbol{\varphi}$ & \textbf{Perm.\ $p$} \\
\midrule
\multicolumn{9}{@{}l}{\textit{Local models}} \\
qwen2.5:7b      & 24 & 956 &  4 & .701 & .233 & 3.01$\times$ & 2.04 & .004 \\
qwen2.5:14b     & 26 & 738 &  8 & .578 & .243 & 2.38$\times$ & 1.45 & .003 \\
qwen2.5:32b     & 27 & 776 &  0 & .571 & .182 & 3.14$\times$ & 1.79 & .027 \\
gemma2:9b       & 26 & 185 &  0 & .657 & .293 & 2.24$\times$ & 1.53 & .695 \\
\midrule
\multicolumn{9}{@{}l}{\textit{Frontier models}} \\
claude-sonnet-4  & 30 & 283 & 37 & .390 & .156 & 2.51$\times$ & 1.24 & .302 \\
gemini-2.0-flash & 30 & 379 & 33 & .753 & .104 & 7.21$\times$ & 3.35 & .096 \\
\bottomrule
\end{tabular}
\end{table}

\begin{table}[h]
\caption{\textbf{AIME 2026 injection results (frontier models only).} Local models are excluded as they produce too few correct chains (${\leq}3$) for injection. Claude shows a strong causal cascade ($3.95\times$, $p < 0.001$); Gemini's lift is positive but underpowered. Treatment accuracy on AIME (80--92\%) is lower than on MATH (94\%), consistent with reduced memorization on novel problems.}
\label{tab:aime_inj}
\centering
\footnotesize
\begin{tabular}{@{}lccccccc@{}}
\toprule
\textbf{Model} & $\boldsymbol{N}$ & \textbf{Ctrl\%} & \textbf{Treat\%} & \textbf{Lift} & \textbf{Fisher $p$} & \textbf{T.acc} \\
\midrule
claude-sonnet-4  & 10 &  8.8 & 34.7 & 3.95$\times$ & $3{\times}10^{-4}$ & 80\% \\
gemini-2.0-flash & 12 &  8.7 & 16.7 & 1.92$\times$ & .199              & 92\% \\
\bottomrule
\end{tabular}
\end{table}

\section{Discussion of Anticipated Concerns}
\label{app:concerns}

We discuss three methodological considerations. PRM800K validation (Appendix~\ref{app:prm800k}) is directly relevant to C1: cascading is \emph{stronger} on gold-standard human labels ($\ratio = 3.2\times$) than on judge labels ($\ratio = 2.4\times$), ruling out judge artifacts.

\paragraph{C1: Judge autocorrelation and self-correction confound.}
A central concern is that the LLM judge may exhibit its own sequential bias: once it labels a step as ``error,'' the corrupted context may bias subsequent labels toward ``error,'' inflating the measured cascade.

\textit{Calibration experiment.}
To directly test this, we run a sequential bias calibration (Appendix~\ref{app:judge_calibration}): we take 40 fully-correct control chains (zero judge errors in the clean version), replace one step with an \emph{obvious} arithmetic error (e.g., ``$2+2=5$''), and keep all subsequent (correct) steps \emph{unchanged}.
We then re-run the judge on both the clean and ``spiked'' versions and compare the false-positive rate (FPR) on post-spike steps.
The judge \emph{does} show immediate sequential bias (45\% FPR on the step directly following the spike), but this bias \textbf{decays rapidly to ${\leq}5\%$ within 2--3 steps} (Table~\ref{tab:judge_calibration}).
This one-step decay profile means the multi-lag autocorrelation we observe (Figure~\ref{fig:autocorr}, significant through lag~5) cannot be attributed to judge bias and reflects genuine model behavior.

Our human audits provide additional direct evidence. On injection chains (Table~\ref{tab:audit}), human annotators found 5.1\% genuine errors versus the judge's ${\sim}27\%$---a ${\sim}5\times$ overestimate. A separate step-level validation on 50 observational chains (Table~\ref{tab:steplevel_audit}) confirms this with judge PPV of 7--11\% ($\kappa = 0.61$--$1.00$ between annotators), yielding a 5--$14\times$ overestimate.
Critically, the \emph{qualitative} conclusions survive: (a) models do produce correct answers despite corrupted chains (75--95\% survival is confirmed by both judge and human), and (b) human annotators independently classify 14\% of surviving chains as unfaithful (ranging from 5\% to 53\% across architectures).
The cascade \emph{magnitude} reported by the judge is likely inflated, but the cascade \emph{existence} and the unfaithfulness phenomenon are confirmed by human annotation and by PRM800K ($\ratio{=}3.2\times$ on gold-standard labels).
Moreover, replication on PRM800K (Appendix~\ref{app:prm800k})---where step labels are assigned by human annotators, not the LLM judge---yields $\ratio = 3.2\times$, demonstrating that the cascade phenomenon is \emph{stronger} on gold-standard labels.
This rules out the hypothesis that observed cascading is primarily a judge artifact.
The relative comparison design (same judge on both conditions) further mitigates level bias, though sequential bias may differentially affect treatment chains.

\paragraph{C2: Out-of-distribution testing and memorization.}
Our primary injection experiments use MATH problems that are plausibly in the models' training data, making memorization a potential mechanism for high survival rates.
Our AIME 2026 replication (Appendix~\ref{app:aime}) provides a partial test: these problems post-date all training cutoffs, yet cascade dynamics persist ($\ratio = 2.4$--$7.2\times$) and Claude still shows significant causal cascading ($3.95\times$ lift, $p < 0.001$).
Notably, treatment accuracy on AIME drops to 80\% (Claude) and 92\% (Gemini) from ${\sim}94\%$ on MATH, suggesting that memorization does contribute to survival rates but does not fully explain the phenomenon.
Further extension to procedurally generated problems would strengthen this evidence.

\paragraph{C3: Quantization effects.}
All open-weight models use Q4\_K\_M quantization via Ollama.
While quantization can alter model behavior, our inclusion of two full-precision frontier API models (Claude Sonnet~4, Gemini~2.0 Flash)---which show the same cascade patterns ($\ratio > 1$, all $p < 0.01$)---provides evidence that the phenomenon is not a quantization artifact.

\paragraph{C4: Self-consistency.}
Our answer-survival finding has implications for self-consistency~\citep{wang2023selfconsistency}: if models retrieve answers independently of their chains, majority voting may succeed via convergent memorization rather than independent reasoning.
Testing whether self-consistency accuracy correlates with $\ratio$ is a natural extension.

\paragraph{C5: Process reward model hypothesis.}
Our data provides a concrete failure case for outcome-based evaluation: ORMs would assign full reward to 75--95\% of injected chains, including those with unfaithful bridging.
The self-excitation ratio $\ratio$ offers a complementary diagnostic (Section~\ref{sec:paradox}), but whether current PRMs detect the specific bridging patterns we document remains an open empirical question.

\section{Independent Validation on Human-Annotated Data (PRM800K)}
\label{app:prm800k}

A key concern with our LLM-as-judge pipeline is whether the observed cascade dynamics reflect genuine model behavior or judge artifacts.
We address this by replicating the core analysis on PRM800K~\citep{lightman2024lets}---a dataset of GPT-4 MATH solutions where \textbf{every step is rated by human annotators}, eliminating any LLM judge involvement.

\paragraph{Data.}
We extract 2,535 solution chains (29,689 steps, 4,090 errors) from the OpenAI PRM800K repository, using the first generated completion at each step (which preserves GPT-4's natural error distribution).
Chains with fewer than 5 steps are excluded.
The human-labeled error rate is 13.8\%, compared to ${\sim}27\%$ from our LLM judge on similar MATH problems---consistent with the judge overestimation ($5$--$10\times$) documented in Section~\ref{sec:audit}.

\paragraph{Results.}
\begin{table}[h]
\caption{\textbf{PRM800K cascade analysis (human-annotated GPT-4 chains).} Self-excitation is \emph{stronger} on gold-standard human labels than on LLM-judge labels ($\ratio = 3.23\times$ vs.\ $2.40\times$ pooled), confirming that cascading is a property of model reasoning, not judge artifacts. AR(1) is preferred by AIC ($\Delta = 2{,}132$). All five autocorrelation lags are significant ($p \approx 0$).}
\label{tab:prm800k}
\centering
\small
\begin{tabular}{@{}l c@{}}
\toprule
\textbf{Metric} & \textbf{PRM800K (Human Labels)} \\
\midrule
Chains / Steps / Errors & 2,535 / 29,689 / 4,090 \\
Error rate (human) & 13.8\% \\
$P(e \mid \text{prev error})$ & 0.388 \\
$P(e \mid \text{prev correct})$ & 0.120 \\
\textbf{Self-excitation $\ratio$} & \textbf{3.23$\times$} \\
AR(1) $\varphi$ [95\% CI] & 1.53 [1.42, 1.64] \\
$\Delta$AIC (Poisson vs.\ AR1) & 2,132 \\
Fisher $p$-value & $3.0 \times 10^{-249}$ \\
Permutation test (5{,}000; $\ratio$-based) & 28.6 SDs above null; $p < 2{\times}10^{-4}$ \\
Autocorrelation (lag 1--5) & all $p < 10^{-74}$ \\
\bottomrule
\end{tabular}
\end{table}

The self-excitation ratio on human labels ($\ratio = 3.23$) is \emph{higher} than the LLM-judge estimate ($\ratio = 2.40$ pooled across five models), with a 95\% bootstrap CI for $\varphi$ of $[1.42, 1.64]$ entirely above zero.
This pattern---stronger cascading on gold-standard labels---is expected: the judge's false positives add noise that attenuates pairwise dependence, while human labels preserve the true sequential structure.
The cascade amplification for a 5-step error run reaches $3.23^4 = 108\times$ under independence---substantially higher than the judge-based estimate of $33\times$.

\paragraph{Significance.}
This replication provides three critical contributions: (1)~it rules out the hypothesis that observed self-excitation is a judge artifact; (2)~it extends the finding to GPT-4, a model not included in our primary experiments; and (3)~it demonstrates that our AR(1) framework generalizes to independently collected, human-annotated datasets.

\end{document}